\documentclass[10pt,twocolumn,letterpaper]{article}
\usepackage[pagenumbers]{cvpr}
\usepackage{booktabs}

\usepackage{multirow}
\usepackage{amsmath,amssymb}
\usepackage{graphicx}
\usepackage{adjustbox}
\usepackage{xurl}
\definecolor{cvprblue}{rgb}{0.21,0.49,0.74}
\usepackage[pagebackref,breaklinks,colorlinks,allcolors=cvprblue]{hyperref}
\graphicspath{{./}}

\def\confName{CVPR}
\def\confYear{2027}

\title{Shared Vision, Simple Decoding: A Strong Brain-to-Image Baseline}
\author{Yimeng Zhang$^{1,2,3,4}$\quad
Jian Wang$^{1,4}$\quad
Bing Zhao$^{3}$\quad
Yan Cui$^{2,4}$\quad
Jianqiang Huang$^{1,4}$\\
$^{1}$Computer Network Information Center, Chinese Academy of Sciences, Beijing, China\\
{\fontsize{11.4}{14.5}\selectfont $^{2}$Hangzhou Institute for Advanced Study, University of Chinese Academy of Sciences, Hangzhou, China}\\
$^{3}$Autonomous Driving Development, NIO, Shanghai, China\\
$^{4}$University of Chinese Academy of Sciences, Beijing, China
}
\begin{document}
\maketitle
\begin{abstract}
Decoding perceived visual stimuli from non-invasive brain recordings (e.g., EEG and MEG) via image retrieval and reconstruction has progressed rapidly. However, recent methods increasingly rely on complex, task-specific pipelines—incorporating bespoke neural encoders, intricate feature fusion, multimodal auxiliary supervision, and separately trained generative priors. Noting that a single pretrained visual backbone inherently captures hierarchical representations spanning low-level appearance to high-level semantics, we ask a fundamental question: Can the native multi-stage features of a single frozen visual backbone serve as a unified foundation for both neural retrieval and reconstruction? In this paper, we propose a minimalist framework that unifies both tasks around a single frozen visual backbone without requiring separate neural pretraining. Specifically, lightweight temporal readers map brain signals directly into the backbone's four-stage feature spaces. For retrieval, we uniformly aggregate stage-wise cosine similarities and optimize a single symmetric contrastive loss directly over the joint matching scores. For reconstruction, a compact query bridge and a spatial readout translate these features into semantic conditions and spatial latents for a frozen generator, bypassing any diffusion prior. Extensive experiments across standard EEG and MEG benchmarks show that our approach achieves state-of-the-art retrieval and reconstruction performance, establishing a clean, scalable baseline for visual brain decoding.
\end{abstract}
\section{Introduction}\label{introduction}

\begin{figure}[t]
\centering
\includegraphics[width=\columnwidth]{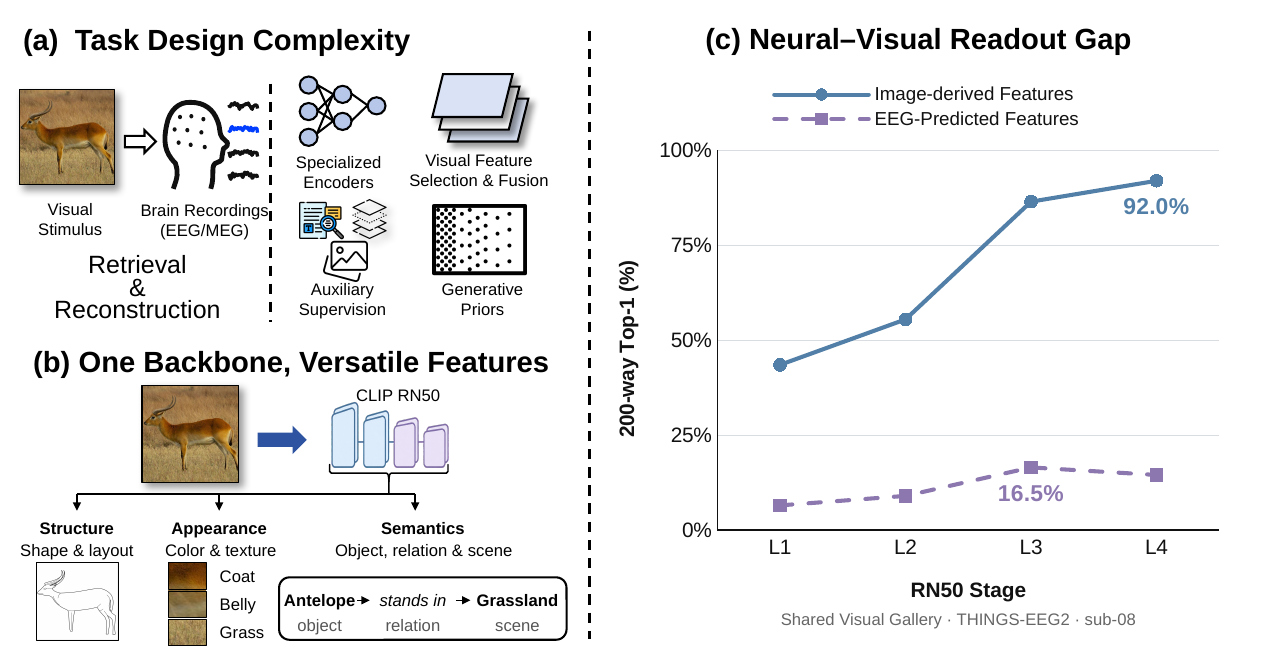}
\caption{\textbf{Motivation.} (a) Existing brain-to-image methods often employ specialized neural encoders, visual feature selection and fusion, auxiliary supervision, or separately trained generative priors. (b) A single pretrained visual backbone provides hierarchical representations spanning spatial structure, appearance, and semantics. (c) We evaluate stage-wise 200-way cross-instance retrieval on 200 held-out concepts from the THINGS-EEG2 training set (sub-08), using five disjoint query and five gallery images per concept. We compare retrieval using CLIP RN50 features directly extracted from images with retrieval using corresponding features predicted from EEG via Ridge regression. The substantial accuracy gap highlights the challenge of recovering discriminative visual representations from neural signals.}
\label{fig:v5-1}
\end{figure}

Decoding visual perception from non-invasive neural recordings, including electroencephalography (EEG) and magnetoencephalography (MEG), is a central challenge in computer vision and brain--computer interfaces. While offering millisecond-level temporal resolution, these stimulus-evoked recordings suffer from low signal-to-noise ratios and substantial variability. Given such neural responses, zero-shot image retrieval aims to identify the viewed image among candidates, whereas natural image reconstruction seeks to synthesize an image reflecting the perceived content. Recent advances in pretrained visual models, cross-modal learning, and generative modeling have substantially improved both tasks.

Much of this progress, however, has been accompanied by increasingly complex and specialized designs. As illustrated in Figure~\ref{fig:v5-1}(a), existing brain-to-image methods encompass a broad range of architectural and training strategies, with representative examples including specialized neural encoders, visual feature selection and fusion, auxiliary multimodal supervision, and separately trained generative priors \cite{eegit2026,shallow2026,hcf2026,samga2026,atm2024,cognitioncapturer2025,brainhive2026,nvol2026}. Despite their different objectives, both retrieval and reconstruction depend on recovering visual information from neural responses, suggesting the possibility of building upon a common visual representation foundation.

Notably, a single pretrained visual backbone already provides complementary representations across its stages, spanning spatial structure, appearance, and semantic content, as illustrated in Figure~\ref{fig:v5-1}(b). Yet strong visual discriminability does not necessarily translate into effective linear EEG readout, as shown in Figure~\ref{fig:v5-1}(c). The question, then, is whether neural responses can be aligned with these stage-wise representations and whether the resulting predictions can be used in the forms required by each task: image-matching scores for retrieval and generation conditions for reconstruction.

\begin{figure*}[t]
\centering
\includegraphics[width=0.9\textwidth]{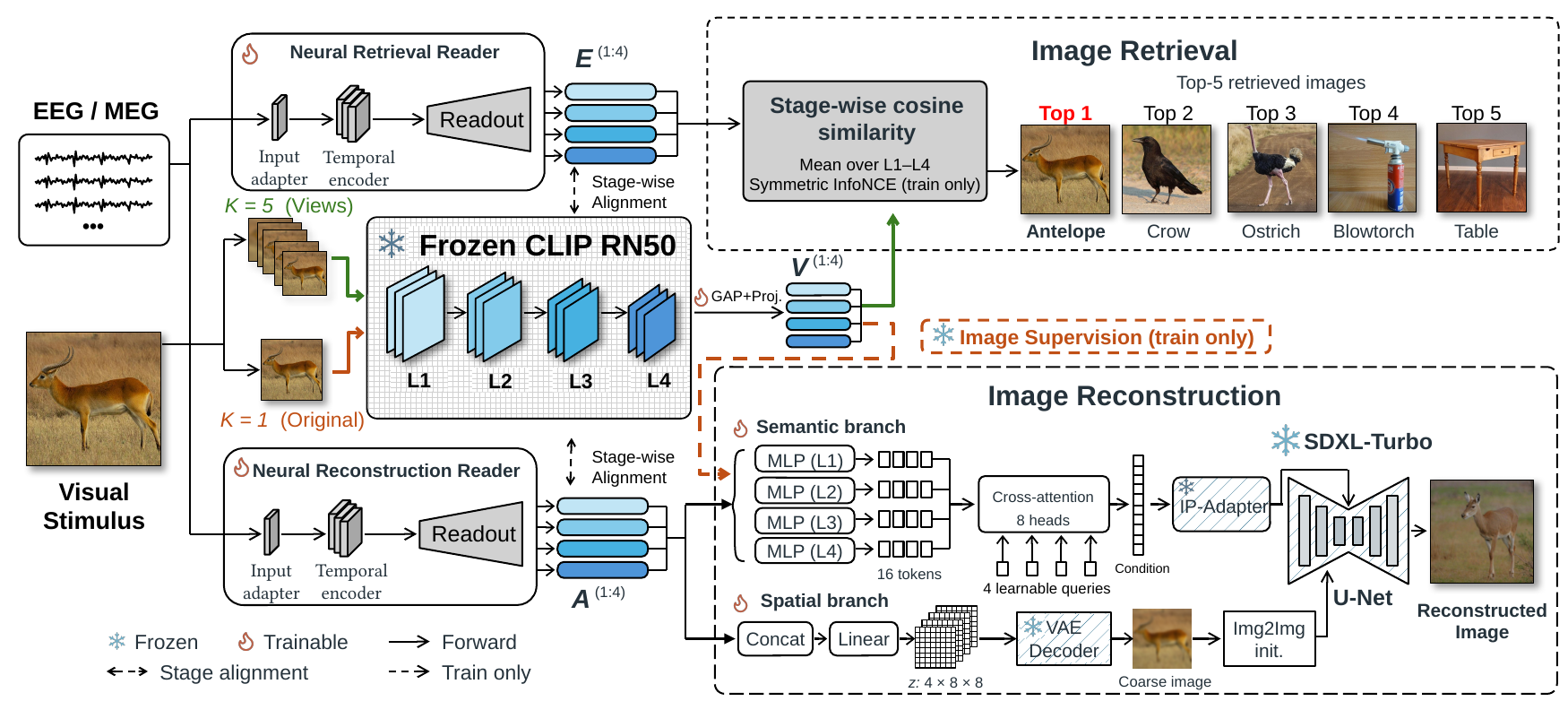}
\caption{\textbf{Overview of our framework.} A single frozen CLIP RN50 provides four-stage visual representations (L1--L4) for image retrieval and reconstruction, with separate task-specific neural readers. For retrieval, stage-wise neural--visual cosine similarities are equally aggregated and optimized through a single symmetric contrastive objective. For reconstruction, a Generator Query Bridge (GQB) predicts semantic conditions for IP-Adapter, while a linear spatial readout predicts VAE latents for coarse image initialization. Both conditions guide the frozen SDXL-Turbo generator, with additional image-side supervision during training.}
\label{fig:v5-2}
\end{figure*}

To investigate this question, we propose a minimalist framework centered on a single frozen CLIP ResNet-50 backbone~\cite{radford2021clip} (Figure~\ref{fig:v5-2}). We leverage its four residual stages as a shared visual representation foundation, with lightweight, task-specific temporal readers mapping neural responses into the corresponding feature spaces. For image retrieval, we aggregate stage-wise neural--visual cosine similarities with fixed equal weights and optimize a single symmetric contrastive objective over the resulting matching scores. For image reconstruction, a task-adapted reader feeds two complementary branches: a Generator Query Bridge (GQB) predicts semantic conditions for IP-Adapter~\cite{ye2023ipadapter}, while a linear spatial readout predicts VAE latents for coarse image initialization. Both conditions guide a frozen SDXL-Turbo generator~\cite{sauer2024add}.

Extensive experiments on EEG and MEG benchmarks demonstrate strong performance in both zero-shot image retrieval and natural image reconstruction. Our framework achieves the best results on seven of eight retrieval metrics among dual-task methods and outperforms the compared retrieval-specialized approaches on within-subject MEG retrieval. For image reconstruction, it leads on five of seven EEG and six of seven MEG metrics. Comprehensive ablations further validate the effectiveness of joint score-level optimization and the complementary roles of semantic and spatial conditioning.

Our main contributions are summarized as follows:

\begin{enumerate}
\def\labelenumi{\arabic{enumi}.}
\setlength{\itemsep}{1pt}
\setlength{\parskip}{0pt}
\item
  \textbf{Shared Visual Representations for Brain-to-Image Decoding.} We establish a common representation foundation for image retrieval and reconstruction using the native four-stage hierarchy of a single frozen visual backbone, demonstrating its potential to support both tasks within a simple and coherent framework.
\item
  \textbf{Simple and Effective Decoding.} We develop lightweight, task-specific mappings from neural signals to multi-stage visual representations. Retrieval directly optimizes equally aggregated stage-wise similarities through a single symmetric contrastive objective, while reconstruction employs a compact semantic query bridge and a linear spatial readout to condition a frozen generator.
\item
  \textbf{A Strong Brain-to-Image Baseline.} Extensive experiments across EEG and MEG benchmarks demonstrate leading retrieval and reconstruction performance among dual-task frameworks and strong competitiveness relative to specialized methods. Comprehensive ablations further validate the effectiveness of the proposed design.
\end{enumerate}

\section{Related Work}\label{related-work}

\subsection{Neural--Visual Representation Learning}
\label{neuralvisual-representation-learning}

NICE \cite{nice2024} established a contrastive paradigm aligning EEG responses with pretrained visual features for zero-shot retrieval. Subsequent works improve neural representations by adapting pretrained Vision Transformers as EEG encoders in EEGiT \cite{eegit2026} and introducing visually guided three-stream encoders in ViEEG \cite{vieeg2026}. Other approaches enhance neural--visual alignment through bidirectional cycle consistency in MB2C \cite{mb2c2024}, uncertainty-aware visual target blurring in UBP \cite{ubp2025}, and language-guided semantic supervision in MindAlign \cite{mindalign2026}. Our framework adopts a direct alignment strategy, mapping neural responses into the multi-stage representations of a single frozen visual backbone through lightweight temporal readers and a joint contrastive objective.

\subsection{Multi-Stage Visual Alignment}
\label{multi-stage-visual-alignment}

Final-layer global embeddings typically emphasize categorical semantics, while intermediate features retain finer perceptual details. Shallow Alignment \cite{shallow2026} demonstrates the utility of intermediate layers in mitigating cross-modal granularity mismatch. HCF \cite{hcf2026} combines EEG-visible layer selection with hierarchical feature fusion, while NVOL \cite{nvol2026} identifies subject-specific intermediate layers based on retrieval performance. SAMGA \cite{samga2026} learns subject-aware aggregation of intermediate visual representations, and BrainHiVE \cite{brainhive2026} combines features from multiple pretrained visual encoders. Our framework instead leverages all four residual stages of a single frozen backbone, aggregating stage-wise neural--visual similarities at the score level with equal weights under a single symmetric contrastive objective. This design enables joint multi-stage alignment without explicit layer selection or learned feature fusion.

\subsection{Brain-Guided Image Reconstruction}
\label{brain-guided-image-reconstruction}

Recovering semantic content and spatial structure from neural responses has motivated diverse reconstruction strategies. DreamDiffusion \cite{dreamdiffusion2024} combines temporal masked EEG pretraining and CLIP alignment with pretrained diffusion-based generation, while ATM \cite{atm2024} employs a diffusion prior to refine EEG-derived embeddings before image synthesis. CognitionCapturer \cite{cognitioncapturer2025} incorporates text and depth supervision alongside a diffusion prior, $\text{D}^2\text{-FOSA}$ \cite{d2fosa2026} combines frequency-aware EEG encoding with dual-diffusion latent alignment, and AVDE \cite{avde2026} adopts next-scale autoregressive generation. Among frameworks supporting both retrieval and reconstruction, BrainHiVE \cite{brainhive2026} combines multiple visual encoders with a fusion prior, NVOL \cite{nvol2026} employs a conditional diffusion prior to reconstruct intermediate visual features from EEG, and UMind \cite{umind2026} learns shared visual and semantic representations through multimodal alignment. Our framework builds both tasks on the same four-stage visual foundation, using a compact semantic query bridge and linear spatial readout to provide complementary conditions for a frozen generator without training a separate generative prior.

\section{Method}\label{method}

As illustrated in Figure~\ref{fig:v5-2}, our framework builds image retrieval and reconstruction upon the four residual stages (L1--L4) of a single frozen CLIP ResNet-50 (RN50). Lightweight, task-specific temporal readers map neural responses into these visual representation spaces. Retrieval directly aggregates stage-wise matching scores, while reconstruction transforms the predicted representations into complementary semantic and spatial conditions for a frozen generator.

\subsection{Shared Visual Representations and Neural Reader}
\label{shared-visual-representations-and-neural-reader}

\textbf{Visual representations.}
Let \(x_i\in\mathbb R^{C\times T}\) denote the neural response to stimulus image \(I_i\), with \(C\) channels and \(T\) time steps. We extract features from all four residual stages (L1--L4) of the frozen CLIP RN50, denoted as \(\mathcal F^{(1)},\ldots,\mathcal F^{(4)}\), with channel dimensions 256, 512, 1024, and 2048. For each stage \(\ell\in\{1,\ldots,4\}\), global average pooling (\(\operatorname{GAP}\)) produces a visual descriptor. We aggregate normalized descriptors across \(K\) image views before applying a trainable linear projection into a 1024-dimensional alignment space:

\begin{equation}
\label{eq:v5-1}
\begin{aligned}
f_{jk}^{(\ell)} &= \operatorname{GAP}\!\left(\mathcal F^{(\ell)}(\mathcal B_k(I_j))\right),\\[3pt]
r_j^{(\ell)} &= \nu\!\left(\frac{1}{K}\sum_{k=1}^{K}\nu(f_{jk}^{(\ell)})\right),\\[3pt]
v_j^{(\ell)} &= \nu\!\left(W_V^{(\ell)}r_j^{(\ell)}+b_V^{(\ell)}\right),
\end{aligned}
\end{equation}

\noindent where \(\mathcal B_k\) denotes the \(k\)-th view transformation, \(\nu(z)=z/\Vert z\Vert_2\) denotes \(\ell_2\) normalization, and \(W_V^{(\ell)},b_V^{(\ell)}\) are learnable projection parameters yielding \(v_j^{(\ell)}\in\mathbb R^{1024}\). Retrieval uses five fixed views (\(K=5\)), comprising the original image and four Gaussian-smoothed variants, whereas reconstruction uses a single original-image view (\(K=1\), \(\mathcal B_1(I_j)=I_j\)). The RN50 backbone remains frozen throughout, and retrieval-trained visual projection heads are kept fixed during reconstruction adaptation.

\textbf{Neural reader.}
A lightweight temporal convolutional reader maps neural responses into four stage-wise embeddings, each corresponding to a projected visual representation \(v_i^{(\ell)}\). Two pointwise convolutions map the \(C\) input channels to 256 and 128 dimensions, followed by two temporal convolutions (kernel size 5, GELU) and adaptive average pooling over 16 temporal bins to form \(h_i\in\mathbb R^{2048}\). A shared projection and four stage-specific heads then produce the neural embeddings:

\begin{equation}
\label{eq:v5-2}
\begin{aligned}
h_i &= \Phi_\theta(x_i)\in\mathbb R^{2048},\\
e_i^{(\ell)} &= W_E^{(\ell)}(W_0h_i+b_0)+b_E^{(\ell)},
\end{aligned}
\end{equation}

\noindent where \(\ell=1,\ldots,L\) with \(L=4\), \(\Phi_\theta\) is the temporal extractor, \(W_0,b_0\) are shared parameters, and \(W_E^{(\ell)},b_E^{(\ell)}\) predict \(e_i^{(\ell)}\in\mathbb R^{1024}\). EEG and MEG use the same architecture, differing only in the input channel dimension \(C\), and are trained independently.

\subsection{Joint Multi-Stage Alignment for Image Retrieval}
\label{joint-multi-stage-alignment-for-image-retrieval}

We perform neural--visual alignment by directly aggregating stage-wise cosine similarities at the score level. Given neural response \(x_i\) and candidate image \(I_j\), the matching score is computed as the fixed equal-weight average of their four stage-wise similarities:

\begin{equation}
\label{eq:v5-3}
s_{ij} = \frac{1}{L} \sum_{\ell=1}^{L}
\nu\left(e_i^{(\ell)}\right)^\top v_j^{(\ell)},
\qquad L=4.
\end{equation}

Over a minibatch of \(B\) neural--image pairs, we optimize a single symmetric contrastive objective directly on the aggregated matching scores:

\begin{equation}
\label{eq:v5-4}
\begin{aligned}
\mathcal L_{\mathrm{ret}}
={}&-\frac{1}{2B}\sum_{i=1}^{B}\Biggl[
\log\frac{\exp(s_{ii}/\tau)}
{\sum_{j=1}^{B}\exp(s_{ij}/\tau)}\\
&\hspace{3em}+
\log\frac{\exp(s_{ii}/\tau)}
{\sum_{j=1}^{B}\exp(s_{ji}/\tau)}
\Biggr],
\end{aligned}
\end{equation}

\noindent where \(\tau\) is the temperature. The contrastive objective jointly optimizes all four stages through their aggregated matching scores, rather than assigning separate contrastive losses to individual stages. The reader, prediction heads, and visual projection heads are trained jointly; at inference, candidates are ranked by \(s_{ij}\).

\subsection{Dual-Branch Conditioning for Image Reconstruction}
\label{dual-branch-conditioning-for-image-reconstruction}

For reconstruction, we introduce complementary semantic and spatial branches atop the four-stage representation foundation. The reconstruction reader is initialized from the retrieval model and independently adapted for generation, producing four-stage outputs
\(A_i=\operatorname{Stack}(a_i^{(1)},a_i^{(2)},a_i^{(3)},a_i^{(4)})\in\mathbb R^{4\times1024}\).

\textbf{Semantic branch.}
A compact Generator Query Bridge (GQB) aggregates multi-stage representations \(Z_i\in\mathbb R^{4\times1024}\) into the native IP-Adapter conditioning space. Using fixed training-derived coordinate-wise mean \(\mu\) and standard deviation \(\sigma\), we standardize the input via \(\widetilde Z_i=\operatorname{Norm}(Z_i;\mu,\sigma)=(Z_i-\mu)\oslash\sigma\), where \(\oslash\) denotes element-wise division. Each stage is mapped by a two-layer MLP \(P_\ell\) into four 256-dimensional tokens. Concatenating all stages yields \(T_i\in\mathbb R^{16\times256}\), which is aggregated by an eight-head cross-attention layer (\(\operatorname{MHA}\)) with four learnable queries \(Q\in\mathbb R^{4\times256}\):

\begin{equation}
\label{eq:v5-5}
\begin{aligned}
T_i &= \operatorname{Concat}_{\ell=1}^{4}
P_\ell\!\left(\widetilde Z_i^{(\ell)}\right),\\[3pt]
H_i &= \operatorname{MHA}(Q,T_i,T_i),\\[3pt]
g_\psi(Z_i;\mu,\sigma) &=
W_o\operatorname{vec}\!\left(\operatorname{LN}(H_i)\right)+b_o,
\end{aligned}
\end{equation}

\noindent where layer normalization (\(\operatorname{LN}\)), flattening, and projection \(W_o,b_o\) produce a 1024-dimensional semantic condition, and \(\psi\) denotes all trainable GQB parameters.

\textbf{Dual-path condition supervision.}
During training, we pass both neural representations \(A_i\) and fixed original-image visual representations \(V_i\in\mathbb R^{4\times1024}\) through the shared GQB. Neural and image-side representations are standardized using separate, fixed statistics computed from their respective training representations. These statistics remain unchanged during semantic adaptation:

\[
\begin{aligned}
\hat c_i^{\mathrm{neu}} &=
g_\psi(A_i;\mu_{\mathrm{neu}},\sigma_{\mathrm{neu}}),\\
\hat c_i^{\mathrm{img}} &=
g_\psi(V_i;\mu_{\mathrm{img}},\sigma_{\mathrm{img}}).
\end{aligned}
\]

Both pathways regress toward the native IP-Adapter condition \(c_i\in\mathbb R^{1024}\), extracted offline using the frozen image encoder associated with IP-Adapter. Using target standard deviation \(\sigma_c\) and condition dimension \(d=1024\), we define a standardized regression loss:

\begin{equation}
\label{eq:v5-6}
\mathcal L_{\mathrm{cond}}(\hat c,c)
=\frac{1}{Bd}\sum_{i=1}^{B}
\left\Vert(\hat c_i-c_i)\oslash\sigma_c\right\Vert_2^2,
\end{equation}

\noindent and jointly optimize the reconstruction reader and GQB via:

\begin{equation}
\label{eq:v5-7}
\mathcal L_{\mathrm{sem}}
=\mathcal L_{\mathrm{align}}(A,V)
+\lambda\left(
\mathcal L_{\mathrm{cond}}^{\mathrm{neu}}
+\frac{1}{3}\mathcal L_{\mathrm{cond}}^{\mathrm{img}}
\right),
\end{equation}

\noindent where
\(\mathcal L_{\mathrm{cond}}^{\mathrm{neu}}
=\mathcal L_{\mathrm{cond}}(\hat c^{\mathrm{neu}},c)\)
and
\(\mathcal L_{\mathrm{cond}}^{\mathrm{img}}
=\mathcal L_{\mathrm{cond}}(\hat c^{\mathrm{img}},c)\)
are the neural-side and image-side losses, respectively. The alignment term \(\mathcal L_{\mathrm{align}}(A,V)\) follows the symmetric contrastive formulation in Eq.~\eqref{eq:v5-4}, using the reconstruction reader outputs \(A\) and original-image visual representations \(V\). 
The coefficient \(\lambda\) is calibrated once per subject and reader seed from reader-gradient norms before loading retrieval weights, and remains fixed during training. The image-side pathway provides auxiliary supervision during training and is not used at inference.

\textbf{Spatial branch.}
We freeze the adapted reconstruction reader, flatten and standardize its outputs using training-set statistics \(\mu_A,\sigma_A\in\mathbb R^{4096}\), and apply a linear readout \(W_{\mathrm{sp}},b_{\mathrm{sp}}\) to predict a 256-dimensional spatial latent:

\begin{equation}
\label{eq:v5-8}
\begin{aligned}
z_i^{\mathrm{sp}} &=
\operatorname{Norm}\left(
\operatorname{vec}(A_i);\mu_A,\sigma_A
\right)\in\mathbb R^{4096},\\
\hat y_i &= W_{\mathrm{sp}}z_i^{\mathrm{sp}}+b_{\mathrm{sp}}
\in\mathbb R^{256}.
\end{aligned}
\end{equation}

The target \(y_i\in\mathbb R^{256}\) is obtained by center-cropping and resizing each training image to \(64\times64\), followed by deterministic encoding with the frozen SDXL VAE~\cite{podell2024sdxl} into a \(4\times8\times8\) latent. The latent is scaled, flattened, and standardized using training-set statistics. We optimize \(W_{\mathrm{sp}},b_{\mathrm{sp}}\) using Smooth L1 and scale-restored cosine losses:

\begin{equation}
\label{eq:v5-9}
\begin{aligned}
\mathcal L_{\mathrm{sp}}
={}&\operatorname{SmoothL1}(\hat y,y)\\
&+0.25\Biggl[
1-\frac{1}{B}\sum_{i=1}^{B}
\cos\left(
\sigma_q\odot\hat y_i,\,
\sigma_q\odot y_i
\right)
\Biggr],
\end{aligned}
\end{equation}

\noindent where \(\sigma_q\in\mathbb R^{256}\) is the target standard deviation and \(\odot\) denotes element-wise multiplication.

\subsection{Reconstruction with a Frozen Image Generator}
\label{reconstruction-with-a-frozen-image-generator}

At inference, given only a test neural recording, the adapted reader and dual branches predict \(\hat c_i^{\mathrm{neu}}\) and \(\hat y_i\). We unstandardize \(\hat y_i\) using training-set statistics \(\mu_q,\sigma_q\) and reshape it into a \(4\times8\times8\) latent \(\hat q_i\). The frozen VAE decoder \(\mathcal D_{\mathrm{VAE}}\) decodes this latent into a coarse image, which is resized to provide structural initialization. Meanwhile, \(\hat c_i^{\mathrm{neu}}\) supplies semantic guidance through IP-Adapter to the frozen SDXL-Turbo image-to-image pipeline \(\mathcal G_{\mathrm{frozen}}\):

\begin{equation}
\label{eq:v5-10}
\begin{aligned}
I_i^{\mathrm{coarse}} &=
U\!\left(\mathcal D_{\mathrm{VAE}}(\hat q_i)\right),\\[3pt]
\hat I_i &= \mathcal G_{\mathrm{frozen}}\!\left(
I_i^{\mathrm{coarse}},
\hat c_i^{\mathrm{neu}},p_0;\xi_i
\right),
\end{aligned}
\end{equation}

\noindent where the VAE decoder applies standard inverse latent scaling, \(U\) denotes resizing the decoded image to \(128\times128\), \(p_0\) is a fixed prompt, and \(\xi_i\) denotes sampling randomness. The image-to-image pipeline subsequently resizes the coarse initialization to the final \(512\times512\) generation resolution.

\section{Experiments}\label{experiments}

We evaluate our framework on zero-shot image retrieval and natural image reconstruction using both EEG and MEG recordings. Our experiments investigate three key questions: (1) How does our framework compare with existing methods on EEG and MEG image retrieval and reconstruction? (2) How do multi-stage representations, joint contrastive optimization, and equal-weight aggregation contribute to retrieval performance? (3) How do the training objectives and complementary semantic and spatial conditions contribute to image reconstruction?

\begin{table*}[t]
\centering
\caption{Comparison of 200-way zero-shot image retrieval on THINGS-EEG2 and THINGS-MEG. Top-1 and Top-5 accuracy are reported in percent. Methods are grouped into (a) frameworks supporting both retrieval and reconstruction and (b) retrieval-specialized approaches. Bold and underline mark the best and second-best results separately within each group.}
\label{tab:v5-1}
\small
\setlength{\tabcolsep}{4pt}
\renewcommand{\arraystretch}{1.12}
\textbf{(a) Retrieval and Reconstruction Methods}
\par\vspace{3pt}
\begin{tabular*}{\textwidth}{@{\extracolsep{\fill}}lcccccccc@{}}
\toprule
& \multicolumn{4}{c}{EEG} & \multicolumn{4}{c}{MEG} \\
\cmidrule(lr){2-5}\cmidrule(lr){6-9}
& \multicolumn{2}{c}{Within-subject} & \multicolumn{2}{c}{Cross-subject} & \multicolumn{2}{c}{Within-subject} & \multicolumn{2}{c}{Cross-subject} \\
\makebox[1.6in][l]{Method} & Top-1 & Top-5 & Top-1 & Top-5 & Top-1 & Top-5 & Top-1 & Top-5 \\
\midrule
ATM~\cite{atm2024} {\scriptsize NeurIPS '24} & 26.13 & 55.32 & 8.24 & 25.36 & -- & -- & -- & -- \\
CognCap (Image)~\cite{cognitioncapturer2025} {\scriptsize AAAI '25} & 33.30 & 60.58 & -- & -- & -- & -- & -- & -- \\
UMind~\cite{umind2026} {\scriptsize Neural Netw. '27} & 33.85 & 66.70 & -- & -- & 19.38 & 44.75 & -- & -- \\
AVDE~\cite{avde2026} {\scriptsize ICLR '26} & 30.00 & 58.20 & 14.30 & 32.90 & -- & -- & -- & -- \\
BrainHiVE~\cite{brainhive2026} {\scriptsize ICLR '26} & 75.70 & 94.60 & \underline{20.00} & \underline{44.10} & \underline{33.70} & \underline{60.50} & \underline{5.40} & \textbf{15.20} \\
D$^2$-FOSA~\cite{d2fosa2026} {\scriptsize CVPR '26} & 38.00 & 70.70 & 13.10 & 34.60 & 27.50 & 55.70 & 3.20 & 10.80 \\
NVOL + CSLS~\cite{nvol2026} {\scriptsize arXiv '26} & \underline{86.40} & \underline{98.50} & 19.90 & \underline{44.10} & -- & -- & -- & -- \\
\midrule
\textbf{Ours} & \textbf{87.42} & \textbf{98.72} & \textbf{21.88} & \textbf{47.73} & \textbf{55.04} & \textbf{79.88} & \textbf{5.83} & \underline{14.67} \\
\bottomrule
\end{tabular*}
\vspace{10pt}

\textbf{(b) Retrieval-Specialized Methods}
\par\vspace{3pt}
\begin{tabular*}{\textwidth}{@{\extracolsep{\fill}}lcccccccc@{}}
\toprule
& \multicolumn{4}{c}{EEG} & \multicolumn{4}{c}{MEG} \\
\cmidrule(lr){2-5}\cmidrule(lr){6-9}
& \multicolumn{2}{c}{Within-subject} & \multicolumn{2}{c}{Cross-subject} & \multicolumn{2}{c}{Within-subject} & \multicolumn{2}{c}{Cross-subject} \\
\makebox[1.6in][l]{Method} & Top-1 & Top-5 & Top-1 & Top-5 & Top-1 & Top-5 & Top-1 & Top-5 \\
\midrule
NICE~\cite{nice2024} {\scriptsize ICLR '24} & 13.80 & 39.50 & 6.20 & 21.40 & 12.80 & 36.00 & -- & -- \\
UBP~\cite{ubp2025} {\scriptsize CVPR '25} & 50.90 & 79.70 & 12.40 & 33.40 & 26.70 & 55.20 & 2.20 & 10.40 \\
HyFI~\cite{hyfi2026} {\scriptsize AAAI '26} & 68.20 & 91.90 & 15.10 & 37.20 & 35.80 & 64.60 & 3.20 & 11.50 \\
EEGiT~\cite{eegit2026} {\scriptsize CVPR '26} & 70.40 & 95.10 & \underline{24.00} & \underline{55.60} & -- & -- & -- & -- \\
NeuroBridge~\cite{neurobridge2026} {\scriptsize AAAI '26} & 63.20 & 89.90 & 19.00 & 45.90 & 32.20 & 60.80 & 3.40 & 12.80 \\
HCF~\cite{hcf2026} {\scriptsize arXiv '26} & 84.60 & 98.20 & 23.40 & 54.90 & -- & -- & -- & -- \\
SAMGA~\cite{samga2026} {\scriptsize arXiv '26} & \textbf{91.30} & \textbf{98.80} & \textbf{34.40} & \textbf{64.80} & \underline{48.10} & \underline{72.50} & \textbf{6.10} & \textbf{16.60} \\
\midrule
\textbf{Ours} & \underline{87.42} & \underline{98.72} & 21.88 & 47.73 & \textbf{55.04} & \textbf{79.88} & \underline{5.83} & \underline{14.67} \\
\bottomrule
\end{tabular*}
\end{table*}

\subsection{Experimental Setup}\label{experimental-setup}

\textbf{Datasets and preprocessing.} We evaluate on THINGS-EEG2 \cite{thingseeg2022} and THINGS-MEG \cite{thingsmeg2023}, containing ten EEG participants and four MEG participants, respectively. THINGS-EEG2 comprises 16,540 training images from 1,654 concepts and 200 test images from unseen concepts, while THINGS-MEG contains 19,848 training images and 200 test stimuli. We use the first 500 ms of post-stimulus EEG responses (63 × 125), consistent with prior temporal decoding analyses showing that performance approaches saturation within this window \cite{atm2024,umind2026,mindalign2026}, and the complete preprocessed 1000 ms MEG interval (271 × 200). Neural responses are normalized using training-derived statistics and averaged across stimulus repetitions. We evaluate both within-subject and cross-subject retrieval, where the latter excludes the held-out participant from training. We further evaluate our framework on Alljoined-1.6M~\cite{alljoined2025}, a large-scale consumer-grade EEG dataset, to assess generalization across recording conditions.

\textbf{Implementation details.} Retrieval is trained for 6,500 updates using AdamW with a batch size of 1,024 and a learning rate of \(10^{-4}\). For reconstruction, the adapted reader and GQB are trained for 5,400 updates, followed by 2,200 updates for the spatial readout. The frozen SDXL-Turbo pipeline produces 512 × 512 images. Experiments are conducted using NVIDIA H200 GPUs.

\textbf{Evaluation metrics.} Retrieval is evaluated using Top-1 and Top-5 accuracy in a 200-way gallery. Reconstruction is assessed with PixCorr, SSIM, AlexNet(2), AlexNet(5), Inception, CLIP, and SwAV. Retrieval results average three training seeds per participant, while reconstruction results average six reader seeds and three generation seeds before computing subject-level means.

\subsection{Comparison with Existing Methods}\label{comparison-with-existing-methods}

\subsubsection{Image Retrieval}\label{image-retrieval}

\textbf{Comparison with dual-task frameworks.} Table~\ref{tab:v5-1}(a) presents the retrieval results of methods supporting both retrieval and reconstruction. Our method achieves the best performance on seven of eight metrics across EEG and MEG. On EEG, it reaches 87.42\% Top-1 and 98.72\% Top-5 accuracy, surpassing NVOL + CSLS. On MEG, it achieves 55.04\% Top-1 and 79.88\% Top-5 accuracy, improving upon BrainHiVE by 21.34 and 19.38 percentage points, respectively. The consistent gains across both modalities highlight the effectiveness of our multi-stage visual representation framework.

\textbf{Comparison with retrieval-specialized methods.} Table~\ref{tab:v5-1}(b) further compares our framework with dedicated retrieval approaches. For within-subject EEG retrieval, our method achieves 87.42\% Top-1 and 98.72\% Top-5 accuracy, outperforming HCF, EEGiT, NeuroBridge, HyFI, and UBP. On MEG, it achieves the highest within-subject retrieval accuracy among all compared methods, surpassing SAMGA by 6.94 and 7.38 percentage points in Top-1 and Top-5 accuracy, respectively. For cross-subject retrieval, our method achieves 21.88\%/47.73\% Top-1/Top-5 accuracy on EEG and 5.83\%/14.67\% on MEG. These results demonstrate that our dual-task framework delivers retrieval performance on par with leading specialized methods, achieving particularly strong results on MEG.

\subsubsection{Image Reconstruction}\label{image-reconstruction}

\textbf{Quantitative comparison.} Table~\ref{tab:v5-2} presents the reconstruction results on THINGS-EEG2 and THINGS-MEG. Our framework achieves the best performance on five of seven EEG metrics, including PixCorr, SSIM, Inception, CLIP, and SwAV. Notably, it improves PixCorr from 0.195 to 0.236 and SSIM from 0.366 to 0.442 over the strongest competing results. On MEG, our method leads on six of seven metrics, achieving 0.165 PixCorr, 0.408 SSIM, and 0.736 Inception identification. These results demonstrate the effectiveness of our shared multi-stage visual representations for natural image reconstruction, delivering strong structural fidelity and semantic consistency across both neural modalities.

\begin{table*}[t]
\centering
\caption{Quantitative reconstruction comparison on THINGS-EEG2 and THINGS-MEG. Metrics are grouped into low-level (pixel and structural correspondence) and high-level (semantic identification and feature distance). Bold and underline mark the best and second-best values within each dataset group. ATM results follow the evaluation protocol of AVDE.}
\label{tab:v5-2}
\small
\setlength{\tabcolsep}{4pt}
\renewcommand{\arraystretch}{1.12}
\begin{tabular*}{\textwidth}{@{\extracolsep{\fill}}lrrrrrrr@{}}
\toprule
 & \multicolumn{2}{c}{Low-level} & \multicolumn{5}{c}{High-level} \\
\cmidrule(lr){2-3}\cmidrule(lr){4-8}
Method & PixCorr$\uparrow$ & SSIM$\uparrow$ & Alex(2)$\uparrow$ & Alex(5)$\uparrow$ & Inception$\uparrow$ & CLIP$\uparrow$ & SwAV$\downarrow$ \\
\midrule
\multicolumn{8}{c}{\textbf{THINGS-EEG2 (10 subjects)}} \\
\midrule
ATM~\cite{atm2024} {\scriptsize NeurIPS '24} & 0.130 & 0.339 & 0.740 & 0.822 & 0.685 & 0.716 & 0.599 \\
CognitionCapturer~\cite{cognitioncapturer2025} {\scriptsize AAAI '25} & 0.150 & 0.347 & 0.754 & 0.623 & 0.669 & 0.715 & 0.590 \\
SeeEEG~\cite{seeeeg2025} {\scriptsize ICCVW '25} & 0.110 & 0.335 & 0.782 & 0.861 & 0.724 & 0.795 & 0.573 \\
BrainHiVE~\cite{brainhive2026} {\scriptsize ICLR '26} & \underline{0.195} & 0.336 & \textbf{0.843} & \textbf{0.905} & \underline{0.756} & \underline{0.808} & \underline{0.554} \\
AVDE~\cite{avde2026} {\scriptsize ICLR '26} & 0.147 & \underline{0.366} & 0.766 & 0.835 & 0.724 & 0.747 & 0.586 \\
\textbf{Ours} & \textbf{0.236} & \textbf{0.442} & \underline{0.839} & \underline{0.902} & \textbf{0.783} & \textbf{0.819} & \textbf{0.507} \\
\addlinespace[3pt]
\midrule
\multicolumn{8}{c}{\textbf{THINGS-MEG (4 subjects)}} \\
\midrule
Brain Decoding~\cite{benchetrit2024} {\scriptsize ICLR '24} & 0.076 & 0.336 & 0.736 & 0.826 & 0.671 & 0.767 & \underline{0.584} \\
BrainHiVE~\cite{brainhive2026} {\scriptsize ICLR '26} & \underline{0.137} & 0.292 & \underline{0.737} & \underline{0.836} & \underline{0.721} & \textbf{0.775} & 0.600 \\
AVDE~\cite{avde2026} {\scriptsize ICLR '26} & 0.124 & \underline{0.339} & 0.728 & 0.801 & 0.685 & 0.720 & 0.651 \\
\textbf{Ours} & \textbf{0.165} & \textbf{0.408} & \textbf{0.759} & \textbf{0.851} & \textbf{0.736} & \underline{0.771} & \textbf{0.542} \\
\bottomrule
\end{tabular*}
\end{table*}

\begin{figure}[t]
\centering
\includegraphics[width=\columnwidth]{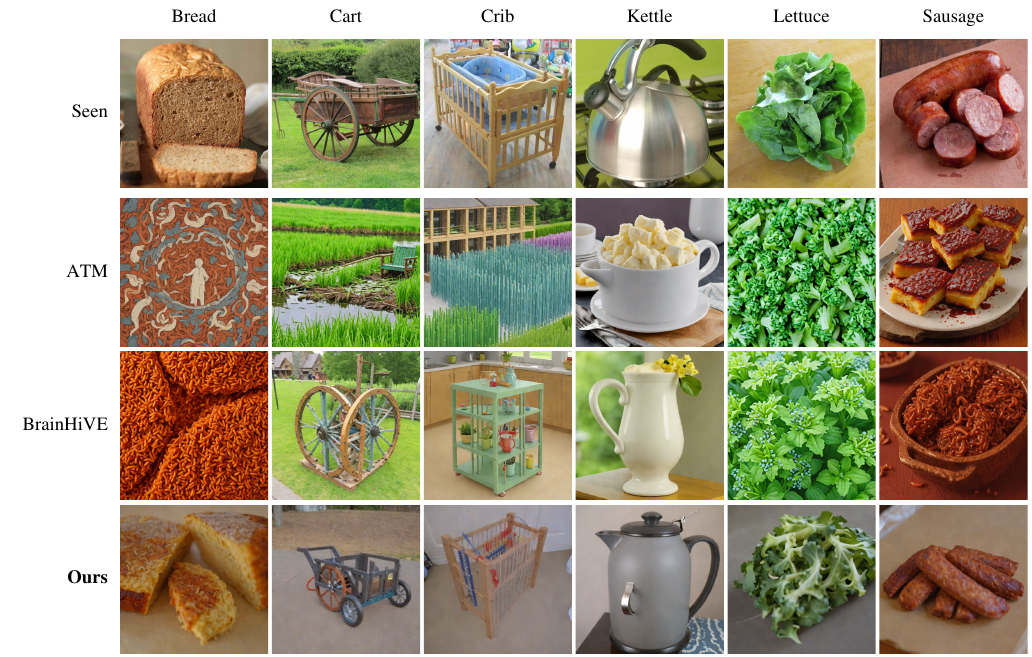}
\caption{\textbf{Qualitative reconstruction on THINGS-EEG2 Subject 08.} Ground-truth images and reconstructions for six visual stimuli. ATM results are from the authors' release, while BrainHiVE is reproduced using its released implementation with a Subject-08-trained brain prior.}
\label{fig:v5-3}
\end{figure}

\textbf{Subject 08 reconstruction.}
Following prior studies \cite{atm2024,cognitioncapturer2025}, we evaluate Subject 08, which exhibits strong visual decodability. Our method achieves 0.265 PixCorr and 0.449 SSIM, surpassing ATM (0.160 and 0.345) and leading on five of seven metrics. Figure~\ref{fig:v5-3} further illustrates improved preservation of object identities and structures compared with ATM and BrainHiVE.

Detailed participant-level retrieval and reconstruction results are provided in the supplementary material.

\subsection{Ablation Studies}\label{ablation-studies}

We conduct controlled ablations to investigate the contributions of visual representations, joint alignment, similarity aggregation, and reconstruction conditioning. Unless otherwise specified, all experiments in this section use THINGS-EEG2 with a 500 ms EEG input.

\subsubsection{Multi-Stage Representations and Joint Alignment}\label{multi-stage-representations-and-joint-alignment}

Table~\ref{tab:v5-3} compares individual visual stages and multi-stage configurations under different alignment and aggregation strategies. Among individual stages, L3 achieves the highest Top-1 accuracy of 85.97\%.

\begin{table}[t]
\centering
\caption{Ablation of visual stages, contrastive objectives, and similarity aggregation. EEG retrieval accuracy (\%) is averaged over ten subjects and three training seeds. L3 $\times$ 4 repeats L3 across four heads. Joint and independent apply a single contrastive loss to the aggregated similarity or separate losses to individual stages, respectively. Learned aggregation uses trainable stage weights. Bold and underline indicate the best and second-best results.}
\label{tab:v5-3}
\small
\setlength{\tabcolsep}{4pt}
\renewcommand{\arraystretch}{1.12}
\begin{tabular}{@{}llrr@{}}
\toprule
Visual stages & Objective / aggregation & Top-1$\uparrow$ & Top-5$\uparrow$ \\
\midrule
L1 & Single-stage & 53.93 & 82.60 \\
L2 & Single-stage & 67.90 & 91.50 \\
L3 & Single-stage & 85.97 & 98.07 \\
L4 & Single-stage & 74.73 & 94.38 \\
\midrule
L3 $\times$ 4 & Joint / equal & 87.20 & 98.52 \\
L1--L4 & Independent / equal & 82.87 & 97.82 \\
L1--L4 & Joint / learned & \textbf{87.83} & \textbf{98.88} \\
L1--L4 (Ours) & Joint / equal & \underline{87.42} & \underline{98.72} \\
\bottomrule
\end{tabular}
\end{table}

Our complete four-stage configuration achieves 87.42\% Top-1 and 98.72\% Top-5 accuracy, outperforming the strongest individual stage. Optimizing a single contrastive loss over the aggregated four-stage similarity improves Top-1 accuracy from 82.87\% to 87.42\%, compared with applying separate losses to individual stages. Meanwhile, equal-weight aggregation performs comparably to learned aggregation (87.42\% vs. 87.83\%). These results highlight the effectiveness of joint multi-stage optimization and show that simple equal-weight matching can effectively leverage the visual hierarchy for accurate retrieval.

\subsubsection{Reconstruction Ablations}\label{reconstruction-ablations}
Table~\ref{tab:v5-4} evaluates the contributions of different training objectives. Removing neural--visual alignment or neural-side condition supervision reduces CLIP identification from 0.8197 to 0.7604 and 0.7626, respectively. Table~\ref{tab:condition-interventions} further examines the complementary roles of semantic and spatial conditioning. Shuffling semantic conditions reduces CLIP identification to 0.5040, whereas shuffling spatial conditions decreases PixCorr from 0.2350 to 0.1785 while largely preserving semantic identification (0.8128). Interestingly, mean semantic conditioning increases SSIM to 0.4544 but reduces CLIP identification to 0.5089, highlighting the distinction between structural similarity and stimulus-specific semantic fidelity.

\begin{table}[t]
\centering
\caption{Training loss ablations. Each variant removes one loss term from Eq.~\eqref{eq:v5-7}: neural--visual alignment, neural-side condition supervision, or image-side condition supervision. Results use three reader and three generation seeds. Bold indicates the best result for each metric.}
\label{tab:v5-4}
\scriptsize
\setlength{\tabcolsep}{2pt}
\renewcommand{\arraystretch}{1.16}
\begin{tabular*}{\columnwidth}{@{\extracolsep{\fill}}lrrrr@{}}
\toprule
& \multicolumn{2}{c}{Low-level} & \multicolumn{2}{c}{High-level} \\
\cmidrule(lr){2-3}\cmidrule(lr){4-5}
\makebox[1.4in][l]{Configuration} & PixCorr$\uparrow$ & SSIM$\uparrow$ & Inception$\uparrow$ & CLIP$\uparrow$ \\
\midrule
No neural--visual alignment & 0.2176 & 0.4417 & 0.7278 & 0.7604 \\
No neural condition loss & 0.2330 & \textbf{0.4455} & 0.7391 & 0.7626 \\
No image condition loss & 0.2296 & 0.4432 & 0.7728 & 0.8066 \\
\midrule
Full objective & \textbf{0.2350} & 0.4420 & \textbf{0.7842} & \textbf{0.8197} \\
\bottomrule
\end{tabular*}
\end{table}

\begin{table}[t]
\centering
\caption{Frozen-model conditioning interventions: shuffling tests sample correspondence; mean replacement removes sample-specific information. Ten subjects, three reader seeds, and three generation seeds. Bold indicates the best result for each metric.}
\label{tab:condition-interventions}
\scriptsize
\setlength{\tabcolsep}{2pt}
\renewcommand{\arraystretch}{1.16}
\begin{tabular*}{\columnwidth}{@{\extracolsep{\fill}}lrrrr@{}}
\toprule
& \multicolumn{2}{c}{Low-level} & \multicolumn{2}{c}{High-level} \\
\cmidrule(lr){2-3}\cmidrule(lr){4-5}
\makebox[1.4in][l]{Configuration} & PixCorr$\uparrow$ & SSIM$\uparrow$ & Inception$\uparrow$ & CLIP$\uparrow$ \\
\midrule
Shuffled semantic & 0.1721 & 0.4240 & 0.5034 & 0.5040 \\
Shuffled spatial & 0.1785 & 0.4386 & 0.7802 & 0.8128 \\
Mean semantic & 0.1866 & \textbf{0.4544} & 0.5055 & 0.5089 \\
Mean spatial & 0.1660 & 0.4305 & \textbf{0.7867} & \textbf{0.8225} \\
\midrule
\textbf{Ours} & \textbf{0.2350} & 0.4420 & 0.7842 & 0.8197 \\
\bottomrule
\end{tabular*}
\end{table}

\subsection{Further Analysis}\label{further-analysis}

\textbf{Visual backbone generalization.}
We evaluate our framework with ImageNet-pretrained RN34, CLIP RN101, and OpenCLIP ConvNeXt-Base. All achieve reconstruction performance comparable to CLIP RN50, with PixCorr ranging from 0.228 to 0.235, SSIM from 0.441 to 0.443, and CLIP identification from 0.814 to 0.820. RN34 achieves 0.229 PixCorr and 0.815 CLIP identification despite its smaller architecture and different pretraining strategy. These results demonstrate the generalizability of our multi-stage framework across visual backbones.

\textbf{Temporal sensitivity.}
We further investigate the effects of EEG observation duration on retrieval and reconstruction. Retrieval Top-1 accuracy increases from 25.72\% at 100 ms to 87.42\% at 500 ms, remaining above 86\% across 400--600 ms. For reconstruction, EEG Subject 08 achieves 0.265 PixCorr, 0.449 SSIM, 0.824 Inception, and 0.843 CLIP identification at 500 ms. Extending the window to 700 ms improves CLIP to 0.857 but reduces PixCorr to 0.251. These results demonstrate strong retrieval performance across a range of observation windows, with distinct temporal preferences for structural and semantic reconstruction.

\textbf{Parameter efficiency.}
Our framework achieves competitive retrieval and reconstruction performance with only 10.45M and 13.07M trainable task-specific parameters, respectively, without complex feature-fusion architectures or separately trained generative priors.

\textbf{Evaluation on consumer-grade EEG.}
We additionally evaluate our framework on Alljoined-1.6M~\cite{alljoined2025}, comprising 20 participants recorded with a 32-channel consumer-grade EEG system. Our framework achieves performance comparable to or better than existing methods in both image retrieval and reconstruction, demonstrating its effectiveness across different EEG recording conditions and larger participant cohorts.

Additional ablations, experimental details, and complete results for the analyses above are provided in the supplementary material.

\section{Conclusion}\label{conclusion}

We present a minimalist framework for neural visual decoding built upon the multi-stage representations of a single frozen visual backbone. Lightweight, task-specific temporal readers map neural responses into four-stage visual spaces. For retrieval, stage-wise similarities are equally aggregated and optimized through a single symmetric contrastive objective. For reconstruction, a semantic query bridge and a linear spatial readout provide complementary conditions to a frozen image generator.

Experiments on EEG and MEG benchmarks demonstrate leading retrieval and reconstruction performance among dual-task frameworks, together with strong competitiveness relative to specialized methods. Controlled ablations validate joint score-level optimization and equal-weight aggregation, as well as the complementary roles of semantic and spatial conditioning. Additional experiments across visual backbones demonstrate the flexibility of our framework.

These findings establish the multi-stage hierarchy of a pretrained visual backbone as a simple and effective foundation for neural image retrieval and reconstruction.

\section{LLM Usage Statement}\label{llm-usage-statement}

Large language models (LLMs), including OpenAI's ChatGPT, were used to assist with manuscript writing and language refinement. The authors reviewed and verified the final manuscript and take full responsibility for its content.
{\small\bibliographystyle{ieeenat_fullname}\bibliography{experiments_references}}
\clearpage
\appendix
\maketitlesupplementary
\raggedbottom
\captionsetup{hypcap=false}
\setcounter{dbltopnumber}{3}
\setlength{\textfloatsep}{12pt plus 2pt minus 2pt}
\setlength{\dbltextfloatsep}{12pt plus 2pt minus 2pt}
\setlength{\floatsep}{10pt plus 2pt minus 2pt}
\setlength{\dblfloatsep}{10pt plus 2pt minus 2pt}

\section{Implementation and Evaluation Details}

\label{sec:supp-setup}

We provide experimental details and extended results for the retrieval and reconstruction studies in Sec.~\ref{experiments}. We first specify the data, training, and evaluation protocols, then report participant-level results, additional reconstruction readout analysis, and evaluations of backbone, temporal, and recording-condition generalization.

\subsection{Neural Data and Retrieval Evaluation}

\label{sec:supp-data}

\textbf{Datasets and preprocessing.} THINGS-EEG2 contains ten participants, 16,540 training images spanning 1,654 concepts, and 200 test images from unseen concepts. The training and test recordings include four and 80 repetitions per image, respectively. We use 63 channels sampled at 250\,Hz and the first 500\,ms after stimulus onset ($63\times125$). THINGS-MEG contains four participants, 19,848 training images, and 200 test stimuli. Under the adopted preprocessing, training and test responses have one and 12 repetitions per image; the full $[0,1000)$\,ms interval yields $271\times200$ inputs. Neural responses are averaged across repetitions, and channel-wise normalization statistics are estimated from training recordings and fixed at evaluation.

\textbf{Retrieval protocol.} Each test image belongs to a different unseen concept, giving a 200-way gallery. Within-subject retrieval trains a separate reader for each participant. Cross-subject retrieval follows a leave-one-subject-out (LOSO) protocol, training on the other participants and evaluating on the held-out participant. Each minibatch contains 1,024 distinct image identities; for LOSO training, one source participant is sampled per identity. Top-1 and Top-5 accuracies are first averaged over three training seeds and then equally over participants. As described in Sec.~\ref{joint-multi-stage-alignment-for-image-retrieval}, the main retrieval setting uses the fixed five-view visual target.

Figure~\ref{fig:v5-1}(c) illustrates stage-wise 200-way cross-instance retrieval on 200 held-out concepts from the THINGS-EEG2 training set (sub-08), using five disjoint query and five gallery images per concept. We compare CLIP RN50 features directly extracted from images with corresponding features predicted from EEG via Ridge regression.

\subsection{Training and Generation Settings}

\label{sec:supp-training}

Table~\ref{tab:supp-hyperparams} summarizes the training schedule for the three task-specific components. The retrieval reader and visual projection heads are optimized jointly using the single symmetric contrastive objective in Eq.~\eqref{eq:v5-4}. The reconstruction reader is initialized from retrieval and adapted with the Generator Query Bridge (GQB), after which it is frozen when fitting the linear spatial readout.

\begin{table*}[!tb]
\centering

\caption{Training hyperparameters for retrieval and reconstruction. The visual backbone and pretrained generative components remain frozen.}

\label{tab:supp-hyperparams}

\small

\setlength{\tabcolsep}{4pt}

\renewcommand{\arraystretch}{1.12}

\begin{tabular*}{\textwidth}{@{\extracolsep{\fill}}llrrll@{}}
\toprule
Training stage & Optimizer & Updates & Batch size & Learning rate & Schedule \\
\midrule
Retrieval reader + visual projection heads & AdamW & 6,500 & 1,024 & $10^{-4}$ & Cosine; 200 warmup updates \\
Reconstruction reader + GQB & AdamW & 5,400 & 128 & $3\times10^{-4}$ & Cosine (6,000-update schedule) \\
Linear spatial readout & AdamW & 2,200 & 128 & $10^{-4}$ & Reader frozen \\
\bottomrule
\end{tabular*}
\end{table*}

\textbf{Optimization details.} Retrieval uses weight decay $10^{-4}$, gradient clipping at norm 1, and contrastive temperature $\tau=0.07$. In reconstruction, the condition-loss coefficient $\lambda$ in Eq.~\eqref{eq:v5-7} is calibrated once for each participant and reader seed on eight training batches, targeting a reader-gradient ratio of 0.30; it remains fixed thereafter. The image-side condition term has weight $1/3$. 

\textbf{Reconstruction with a frozen image generator.} We use SDXL-Turbo with its frozen VAE and IP-Adapter. The predicted $4\times8\times8$ VAE latent is decoded into a coarse image, which is resized to $128\times128$ to provide structural initialization for image-to-image generation at $512\times512$. The Euler ancestral sampler is configured with five steps, strength 0.65, IP-Adapter scale 1.75, and classifier-free guidance scale zero. All stimuli share the prompt ``a natural object photo''. The three generation base seeds are 141401, 141701, and 142001, each offset by the stimulus index.

\subsection{Reconstruction Metrics and Aggregation}

\label{sec:supp-metrics}

\textbf{Image evaluation.} Ground-truth images are square-cropped and resized to $512\times512$ using bicubic interpolation. PixCorr and SSIM are computed after a common antialiased resize to $425\times425$. PixCorr measures Pearson correlation between matched RGB images; SSIM uses grayscale images with Gaussian weighting ($\sigma=1.5$). AlexNet(2), AlexNet(5), Inception, and CLIP measure pairwise identification in the corresponding pretrained feature spaces. Let $c_{ij}$ denote the feature correlation between reconstruction $i$ and ground-truth image $j$. The identification score of image $i$ is

\begin{equation}
\label{eq:supp-identification}
a_i=\frac{1}{199}\sum_{j\ne i}\mathbb{1}[c_{ii}>c_{ij}].
\end{equation}

We average these scores over all 200 images; chance performance is $50\%$. SwAV measures matched-image feature distance, where lower is better.

\textbf{Aggregation.} Reconstruction results average six reader seeds and three generation seeds per participant before computing subject-level means. The controlled ablations use matched subsets of three reader seeds with two or three generation seeds, as specified in their captions. These aggregation rules are shared by EEG and MEG.

\section{Complete Results on EEG and MEG}

\label{sec:supp-complete}

\subsection{Participant-Level Retrieval}

Table~\ref{tab:supp-participant-retrieval} expands the within- and cross-subject retrieval results in Table~\ref{tab:v5-1} to individual participants.

\begin{table*}[!tb]
\centering
\caption{Participant-level 200-way zero-shot image retrieval on (a) THINGS-EEG2 and (b) THINGS-MEG (\%). Top-1 and Top-5 accuracy are averaged over three training seeds per subject; Avg denotes the equal-weight subject mean.}
\label{tab:supp-participant-retrieval}
\small
\setlength{\tabcolsep}{2pt}
\renewcommand{\arraystretch}{1.12}
\begin{minipage}[t]{0.48\textwidth}
\centering
\textbf{(a) THINGS-EEG2}\par\vspace{3pt}
\begin{tabular*}{\linewidth}{@{\extracolsep{\fill}}lrrrr@{}}
\toprule
& \multicolumn{2}{c}{Within-subject} & \multicolumn{2}{c}{Cross-subject} \\
\cmidrule(lr){2-3}\cmidrule(lr){4-5}
Participant & Top-1 $\uparrow$ & Top-5 $\uparrow$ & Top-1 $\uparrow$ & Top-5 $\uparrow$ \\
\midrule
sub-01 & 90.50 & 98.33 & 32.33 & 60.83 \\
sub-02 & 88.33 & 99.67 & 29.67 & 60.00 \\
sub-03 & 86.17 & 97.83 & 10.67 & 28.83 \\
sub-04 & 83.83 & 98.33 & 21.17 & 48.83 \\
sub-05 & 81.50 & 97.17 & 15.83 & 41.33 \\
sub-06 & 89.67 & 99.67 & 17.50 & 39.17 \\
sub-07 & 82.17 & 98.50 & 20.83 & 48.83 \\
sub-08 & 92.50 & 99.50 & 19.50 & 41.50 \\
sub-09 & 89.50 & 99.50 & 13.17 & 37.33 \\
sub-10 & 90.00 & 98.67 & 38.17 & 70.67 \\
\addlinespace[2pt]
Avg & 87.42 & 98.72 & 21.88 & 47.73 \\
\bottomrule
\end{tabular*}
\end{minipage}\hfill
\begin{minipage}[t]{0.48\textwidth}
\centering
\textbf{(b) THINGS-MEG}\par\vspace{3pt}
\begin{tabular*}{\linewidth}{@{\extracolsep{\fill}}lrrrr@{}}
\toprule
& \multicolumn{2}{c}{Within-subject} & \multicolumn{2}{c}{Cross-subject} \\
\cmidrule(lr){2-3}\cmidrule(lr){4-5}
Participant & Top-1 $\uparrow$ & Top-5 $\uparrow$ & Top-1 $\uparrow$ & Top-5 $\uparrow$ \\
\midrule
sub-01 & 33.33 & 64.67 & 4.00 & 10.33 \\
sub-02 & 77.67 & 96.67 & 8.50 & 17.33 \\
sub-03 & 69.33 & 89.83 & 6.17 & 17.67 \\
sub-04 & 39.83 & 68.33 & 4.67 & 13.33 \\
\addlinespace[2pt]
Avg & 55.04 & 79.88 & 5.83 & 14.67 \\
\bottomrule
\end{tabular*}
\end{minipage}
\end{table*}

Within-subject EEG retrieval remains strong for all ten participants, with Top-1 accuracy ranging from 81.50\% to 92.50\%. MEG shows greater participant variation (33.33\%--77.67\%). LOSO retrieval is substantially more challenging for both modalities, reaching mean Top-1 accuracies of 21.88\% for EEG and 5.83\% for MEG.

\subsection{Participant-Level Reconstruction}

Table~\ref{tab:supp-participant-reconstruction} shows a mean PixCorr of 0.2358 on EEG and 0.1646 on MEG for our framework. Among EEG participants, Subject 08 attains the highest PixCorr (0.2650), AlexNet(5) identification (0.9261), and Inception identification (0.8239). On MEG, Subject 02 leads on most metrics.

\begin{table*}[!tb]
\centering

\caption{Participant-level image reconstruction on (a) THINGS-EEG2 (500\,ms) and (b) THINGS-MEG (1000\,ms), corresponding to the cohort averages in Table~\ref{tab:v5-2}. Values average six reader seeds and three generation seeds per participant; Avg denotes the equal-weight subject mean.}

\label{tab:supp-participant-reconstruction}

\footnotesize

\setlength{\tabcolsep}{4pt}

\renewcommand{\arraystretch}{1.04}

\textbf{(a) THINGS-EEG2 (10 subjects)}
\par\vspace{3pt}
\begin{tabular*}{\textwidth}{@{\extracolsep{\fill}}lrrrrrrr@{}}
\toprule
 & \multicolumn{2}{c}{Low-level} & \multicolumn{5}{c}{High-level} \\
\cmidrule(lr){2-3}\cmidrule(lr){4-8}
Participant & PixCorr $\uparrow$ & SSIM $\uparrow$ & Alex(2) $\uparrow$ & Alex(5) $\uparrow$ & Inception $\uparrow$ & CLIP $\uparrow$ & SwAV $\downarrow$ \\
\midrule
sub-01 & 0.2306 & 0.4439 & 0.8302 & 0.8823 & 0.7617 & 0.7771 & 0.5285 \\
sub-02 & 0.2243 & 0.4433 & 0.8425 & 0.9052 & 0.7761 & 0.8185 & 0.5107 \\
sub-03 & 0.2399 & 0.4408 & 0.8333 & 0.8937 & 0.7866 & 0.8218 & 0.5085 \\
sub-04 & 0.2100 & 0.4333 & 0.8190 & 0.9037 & 0.8060 & 0.8459 & 0.4988 \\
sub-05 & 0.2300 & 0.4356 & 0.8333 & 0.8835 & 0.7264 & 0.7983 & 0.5251 \\
sub-06 & 0.2511 & 0.4369 & 0.8537 & 0.9159 & 0.7881 & 0.8258 & 0.4994 \\
sub-07 & 0.2139 & 0.4406 & 0.8215 & 0.8931 & 0.7812 & 0.8155 & 0.5059 \\
sub-08 & 0.2650 & 0.4493 & 0.8584 & 0.9261 & 0.8239 & 0.8429 & 0.4870 \\
sub-09 & 0.2596 & 0.4477 & 0.8475 & 0.9039 & 0.7791 & 0.8106 & 0.5046 \\
sub-10 & 0.2335 & 0.4500 & 0.8480 & 0.9093 & 0.8028 & 0.8346 & 0.4998 \\
\addlinespace[2pt]
Avg & 0.2358 & 0.4421 & 0.8387 & 0.9017 & 0.7832 & 0.8191 & 0.5068 \\
\bottomrule
\end{tabular*}

\vspace{10pt}

\textbf{(b) THINGS-MEG (4 subjects)}
\par\vspace{3pt}
\begin{tabular*}{\textwidth}{@{\extracolsep{\fill}}lrrrrrrr@{}}
\toprule
 & \multicolumn{2}{c}{Low-level} & \multicolumn{5}{c}{High-level} \\
\cmidrule(lr){2-3}\cmidrule(lr){4-8}
Participant & PixCorr $\uparrow$ & SSIM $\uparrow$ & Alex(2) $\uparrow$ & Alex(5) $\uparrow$ & Inception $\uparrow$ & CLIP $\uparrow$ & SwAV $\downarrow$ \\
\midrule
sub-01 & 0.1277 & 0.3905 & 0.6994 & 0.8093 & 0.6768 & 0.7266 & 0.5711 \\
sub-02 & 0.2110 & 0.4204 & 0.8271 & 0.9176 & 0.8001 & 0.8293 & 0.5043 \\
sub-03 & 0.1763 & 0.4091 & 0.7879 & 0.8702 & 0.7548 & 0.7939 & 0.5315 \\
sub-04 & 0.1433 & 0.4113 & 0.7230 & 0.8060 & 0.7121 & 0.7354 & 0.5602 \\
\addlinespace[2pt]
Avg & 0.1646 & 0.4078 & 0.7594 & 0.8508 & 0.7360 & 0.7713 & 0.5418 \\
\bottomrule
\end{tabular*}
\end{table*}

\subsection{Subject 08 Comparison}

Table~\ref{tab:supp-sub08} extends the Subject 08 analysis in Sec.~\ref{image-reconstruction}. Our method achieves 0.265 PixCorr and 0.449 SSIM, compared with 0.160 and 0.345 for ATM. It leads the compared methods on five of seven metrics: PixCorr, SSIM, AlexNet(5), Inception, and SwAV.

\begin{table*}[!tb]
\centering

\caption{Quantitative reconstruction comparison on THINGS-EEG2 Subject 08. Metrics are grouped into low-level (pixel and structural correspondence) and high-level (semantic identification and feature distance), as in the main paper. Bold and underline denote the best and second-best results.}

\label{tab:supp-sub08}

\small

\setlength{\tabcolsep}{4pt}

\renewcommand{\arraystretch}{1.12}

\begin{tabular*}{\textwidth}{@{\extracolsep{\fill}}lrrrrrrr@{}}
\toprule
 & \multicolumn{2}{c}{Low-level} & \multicolumn{5}{c}{High-level} \\
\cmidrule(lr){2-3}\cmidrule(lr){4-8}
Method & PixCorr $\uparrow$ & SSIM $\uparrow$ & Alex(2) $\uparrow$ & Alex(5) $\uparrow$ & Inception $\uparrow$ & CLIP $\uparrow$ & SwAV $\downarrow$ \\
\midrule
ATM~\cite{atm2024} {\scriptsize NeurIPS '24} & 0.160 & 0.345 & 0.776 & 0.866 & 0.734 & 0.786 & 0.582 \\
CognitionCapturer~\cite{cognitioncapturer2025} {\scriptsize AAAI '25} & 0.175 & 0.366 & 0.760 & 0.610 & 0.721 & 0.744 & 0.577 \\
SeeEEG~\cite{seeeeg2025} {\scriptsize ICCVW '25} & 0.130 & 0.344 & 0.809 & 0.904 & 0.784 & \textbf{0.869} & 0.539 \\
AVDE~\cite{avde2026} {\scriptsize ICLR '26} & 0.188 & \underline{0.396} & 0.817 & 0.889 & 0.765 & 0.795 & 0.557 \\
BrainHiVE~\cite{brainhive2026} {\scriptsize ICLR '26} & \underline{0.227} & 0.361 & \textbf{0.878} & \underline{0.924} & \underline{0.796} & 0.826 & \underline{0.531} \\
NVOL~\cite{nvol2026} {\scriptsize arXiv '26} & 0.176 & 0.366 & -- & -- & 0.737 & 0.799 & 0.552 \\
\textbf{Ours} & \textbf{0.265} & \textbf{0.449} & \underline{0.858} & \textbf{0.926} & \textbf{0.824} & \underline{0.843} & \textbf{0.487} \\
\bottomrule
\end{tabular*}
\end{table*}

\subsection{Variation Across Participants and Seeds}

For all seven metrics on EEG and MEG, participant SD exceeds reader SD and generation SD. For example, EEG PixCorr has a participant SD of 0.0183, compared with 0.0019 for reader seeds and 0.0010 for generation seeds.

\begin{table*}[!tb]
\centering

\caption{Reconstruction variation on (a) THINGS-EEG2 and (b) THINGS-MEG. SD is the sample standard deviation of marginal means: participant SD averages reader and generation seeds; reader SD averages participants and generation seeds; generation SD averages participants and reader seeds.}

\label{tab:supp-stability}

\footnotesize

\setlength{\tabcolsep}{3pt}

\renewcommand{\arraystretch}{1.0}

\textbf{(a) THINGS-EEG2}
\par\vspace{3pt}
\begin{tabular*}{\textwidth}{@{\extracolsep{\fill}}lrrrrrrr@{}}
\toprule
 & \multicolumn{2}{c}{Low-level} & \multicolumn{5}{c}{High-level} \\
\cmidrule(lr){2-3}\cmidrule(lr){4-8}
Statistic & PixCorr $\uparrow$ & SSIM $\uparrow$ & Alex(2) $\uparrow$ & Alex(5) $\uparrow$ & Inception $\uparrow$ & CLIP $\uparrow$ & SwAV $\downarrow$ \\
\midrule
Mean & 0.2358 & 0.4421 & 0.8387 & 0.9017 & 0.7832 & 0.8191 & 0.5068 \\
Participant SD & 0.0183 & 0.0058 & 0.0133 & 0.0138 & 0.0266 & 0.0207 & 0.0124 \\
Reader SD & 0.0019 & 0.0008 & 0.0017 & 0.0009 & 0.0021 & 0.0014 & 0.0019 \\
Generation SD & 0.0010 & 0.0002 & 0.0027 & 0.0022 & 0.0015 & 0.0007 & 0.0014 \\
\bottomrule
\end{tabular*}

\vspace{8pt}

\textbf{(b) THINGS-MEG}
\par\vspace{3pt}
\begin{tabular*}{\textwidth}{@{\extracolsep{\fill}}lrrrrrrr@{}}
\toprule
 & \multicolumn{2}{c}{Low-level} & \multicolumn{5}{c}{High-level} \\
\cmidrule(lr){2-3}\cmidrule(lr){4-8}
Statistic & PixCorr $\uparrow$ & SSIM $\uparrow$ & Alex(2) $\uparrow$ & Alex(5) $\uparrow$ & Inception $\uparrow$ & CLIP $\uparrow$ & SwAV $\downarrow$ \\
\midrule
Mean & 0.1646 & 0.4078 & 0.7594 & 0.8508 & 0.7360 & 0.7713 & 0.5418 \\
Participant SD & 0.0370 & 0.0125 & 0.0586 & 0.0535 & 0.0533 & 0.0489 & 0.0301 \\
Reader SD & 0.0028 & 0.0018 & 0.0042 & 0.0038 & 0.0043 & 0.0035 & 0.0016 \\
Generation SD & 0.0023 & 0.0009 & 0.0028 & 0.0039 & 0.0019 & 0.0026 & 0.0009 \\
\bottomrule
\end{tabular*}
\end{table*}

\section{Multi-Stage Representations for Image Reconstruction}

\label{sec:supp-ablations}

The retrieval ablation in Table~\ref{tab:v5-3} validates joint score-level optimization of the equally aggregated stage-wise similarities. Table~\ref{tab:supp-readout} varies the stage inputs to semantic conditioning (GQB) or spatial conditioning (linear readout) using a common adapted reader. Each semantic configuration refits the GQB with the spatial branch fixed; each spatial configuration refits the linear readout while retaining the semantic condition. The other branch uses the four-stage representation.

Access to L1--L4 improves PixCorr over every single-stage option in both branches. For semantic conditioning, the four-stage representation also increases CLIP identification from 0.8025 with L3 to 0.8145, whereas L4 alone obtains the highest SSIM (0.4473). For spatial conditioning, the four-stage representation yields 0.2326 PixCorr versus 0.2157 for L3, with only small differences among variants in semantic identification.

\begin{table*}[!tb]
\centering

\caption{Ablation of visual-stage inputs for (a) semantic conditioning (GQB) and (b) spatial conditioning (linear readout). Ten EEG subjects; three reader seeds and two generation seeds. Bold and underline indicate the best and second-best results within each branch.}

\label{tab:supp-readout}

\footnotesize

\setlength{\tabcolsep}{5pt}

\renewcommand{\arraystretch}{1.0}

\textbf{(a) Semantic conditioning (GQB)}
\par\vspace{3pt}
\begin{tabular*}{\textwidth}{@{\extracolsep{\fill}}lrrrrrrr@{}}
\toprule
 & \multicolumn{2}{c}{Low-level} & \multicolumn{5}{c}{High-level} \\
\cmidrule(lr){2-3}\cmidrule(lr){4-8}
Stages & PixCorr $\uparrow$ & SSIM $\uparrow$ & Alex(2) $\uparrow$ & Alex(5) $\uparrow$ & Inception $\uparrow$ & CLIP $\uparrow$ & SwAV $\downarrow$ \\
\midrule
All stages & \textbf{0.2328} & 0.4426 & \textbf{0.8399} & \textbf{0.9005} & \textbf{0.7802} & \textbf{0.8145} & \textbf{0.5067} \\
L1 & 0.2188 & 0.4408 & 0.8244 & 0.8749 & 0.7206 & 0.7644 & 0.5246 \\
L2 & \underline{0.2254} & 0.4435 & \underline{0.8280} & 0.8889 & 0.7518 & 0.7881 & 0.5140 \\
L3 & 0.2240 & \underline{0.4440} & 0.8211 & \underline{0.8902} & \underline{0.7715} & \underline{0.8025} & \underline{0.5086} \\
L4 & 0.2230 & \textbf{0.4473} & 0.7971 & 0.8720 & 0.7642 & 0.7957 & 0.5141 \\
\bottomrule
\end{tabular*}

\vspace{8pt}

\textbf{(b) Spatial conditioning (linear readout)}
\par\vspace{3pt}
\begin{tabular*}{\textwidth}{@{\extracolsep{\fill}}lrrrrrrr@{}}
\toprule
 & \multicolumn{2}{c}{Low-level} & \multicolumn{5}{c}{High-level} \\
\cmidrule(lr){2-3}\cmidrule(lr){4-8}
Stages & PixCorr $\uparrow$ & SSIM $\uparrow$ & Alex(2) $\uparrow$ & Alex(5) $\uparrow$ & Inception $\uparrow$ & CLIP $\uparrow$ & SwAV $\downarrow$ \\
\midrule
All stages & \textbf{0.2326} & \textbf{0.4420} & \textbf{0.8411} & \textbf{0.9025} & 0.7838 & 0.8194 & \textbf{0.5063} \\
L1 & 0.2099 & 0.4372 & 0.8285 & 0.8963 & 0.7842 & 0.8207 & 0.5068 \\
L2 & 0.2154 & 0.4382 & 0.8316 & \underline{0.8993} & \underline{0.7861} & 0.8208 & 0.5066 \\
L3 & \underline{0.2157} & \underline{0.4385} & \underline{0.8329} & 0.8991 & 0.7859 & \underline{0.8214} & \underline{0.5064} \\
L4 & 0.2120 & 0.4375 & 0.8321 & 0.8984 & \textbf{0.7879} & \textbf{0.8218} & 0.5065 \\
\bottomrule
\end{tabular*}
\end{table*}

\subsection{Training Objectives and Reader Initialization}
\label{sec:supp-training-ablations}

Table~\ref{tab:supp-loss-full} extends the training-loss ablations of Table~\ref{tab:v5-4} to all seven reconstruction metrics. The ordering is unchanged: removing neural--visual alignment or neural-side condition supervision reduces both structural and semantic metrics, most clearly in the identification metrics, where AlexNet(5) drops from 0.9017 to 0.8403 and 0.8814, respectively. Removing the image-side condition loss leaves PixCorr and SSIM nearly unchanged (0.2296 and 0.4432) while reducing CLIP identification from 0.8197 to 0.8066.

\begin{table*}[!tb]
\centering
\caption{Complete seven-metric training-loss ablations on THINGS-EEG2, extending Table~\ref{tab:v5-4}. Ten subjects, three reader seeds, and three generation seeds. Bold indicates the best result for each metric.}
\label{tab:supp-loss-full}
\small
\setlength{\tabcolsep}{4pt}
\renewcommand{\arraystretch}{1.12}
\begin{tabular*}{\textwidth}{@{\extracolsep{\fill}}lrrrrrrr@{}}
\toprule
 & \multicolumn{2}{c}{Low-level} & \multicolumn{5}{c}{High-level} \\
\cmidrule(lr){2-3}\cmidrule(lr){4-8}
Configuration & PixCorr $\uparrow$ & SSIM $\uparrow$ & Alex(2) $\uparrow$ & Alex(5) $\uparrow$ & Inception $\uparrow$ & CLIP $\uparrow$ & SwAV $\downarrow$ \\
\midrule
No neural--visual alignment & 0.2176 & 0.4417 & 0.7773 & 0.8403 & 0.7278 & 0.7604 & 0.5511 \\
No neural condition loss & 0.2330 & \textbf{0.4455} & 0.8270 & 0.8814 & 0.7391 & 0.7626 & 0.5320 \\
No image condition loss & 0.2296 & 0.4432 & 0.8265 & 0.8907 & 0.7728 & 0.8066 & 0.5099 \\
\midrule
Full objective & \textbf{0.2350} & 0.4420 & \textbf{0.8396} & \textbf{0.9017} & \textbf{0.7842} & \textbf{0.8197} & \textbf{0.5064} \\
\bottomrule
\end{tabular*}
\end{table*}

Table~\ref{tab:supp-interventions-full} extends the frozen-model conditioning interventions of Table~\ref{tab:condition-interventions} to all seven metrics. Shuffling semantic conditions lowers every identification metric toward chance (0.5034--0.5678) and increases SwAV distance to 0.6525, whereas shuffling spatial conditions preserves identification (CLIP 0.8128) but reduces PixCorr from 0.2350 to 0.1785. Mean-semantic replacement is reported in Table~\ref{tab:condition-interventions} under the four headline metrics.

\begin{table*}[!tb]
\centering
\caption{Complete seven-metric frozen-model conditioning interventions on THINGS-EEG2, extending Table~\ref{tab:condition-interventions}. Ten subjects, three reader seeds, and three generation seeds. Bold indicates the best result for each metric.}
\label{tab:supp-interventions-full}
\small
\setlength{\tabcolsep}{4pt}
\renewcommand{\arraystretch}{1.12}
\begin{tabular*}{\textwidth}{@{\extracolsep{\fill}}lrrrrrrr@{}}
\toprule
 & \multicolumn{2}{c}{Low-level} & \multicolumn{5}{c}{High-level} \\
\cmidrule(lr){2-3}\cmidrule(lr){4-8}
Configuration & PixCorr $\uparrow$ & SSIM $\uparrow$ & Alex(2) $\uparrow$ & Alex(5) $\uparrow$ & Inception $\uparrow$ & CLIP $\uparrow$ & SwAV $\downarrow$ \\
\midrule
Shuffled semantic & 0.1721 & 0.4240 & 0.5678 & 0.5392 & 0.5034 & 0.5040 & 0.6525 \\
Shuffled spatial & 0.1785 & 0.4386 & 0.7912 & 0.8805 & 0.7802 & 0.8128 & 0.5107 \\
Mean spatial & 0.1660 & 0.4305 & 0.8154 & 0.8912 & \textbf{0.7867} & \textbf{0.8225} & 0.5067 \\
\midrule
Original conditions & \textbf{0.2350} & \textbf{0.4420} & \textbf{0.8396} & \textbf{0.9017} & 0.7842 & 0.8197 & \textbf{0.5064} \\
\bottomrule
\end{tabular*}
\end{table*}

Table~\ref{tab:supp-init} reports a reader-initialization control under the same three-reader and three-generation-seed setting. Initializing the reconstruction reader from the retrieval model improves PixCorr (0.2350 \emph{vs.} 0.2300) and semantic identification (CLIP 0.8197 \emph{vs.} 0.8115, Inception 0.7842 \emph{vs.} 0.7787), whereas random initialization yields a marginally higher SSIM (0.4436 \emph{vs.} 0.4420) with SwAV distance essentially unchanged.

\begin{table*}[!tb]
\centering
\caption{Reader-initialization control on THINGS-EEG2, averaged over ten subjects, three readers, and three generation seeds. The objective and readout architecture are shared. Bold and underline indicate the best and second-best results.}
\label{tab:supp-init}
\small
\setlength{\tabcolsep}{4pt}
\renewcommand{\arraystretch}{1.12}
\begin{tabular*}{\textwidth}{@{\extracolsep{\fill}}lrrrrrrr@{}}
\toprule
 & \multicolumn{2}{c}{Low-level} & \multicolumn{5}{c}{High-level} \\
\cmidrule(lr){2-3}\cmidrule(lr){4-8}
Reader initialization & PixCorr $\uparrow$ & SSIM $\uparrow$ & Alex(2) $\uparrow$ & Alex(5) $\uparrow$ & Inception $\uparrow$ & CLIP $\uparrow$ & SwAV $\downarrow$ \\
\midrule
Retrieval initialization & \textbf{0.2350} & \underline{0.4420} & \textbf{0.8396} & \textbf{0.9017} & \textbf{0.7842} & \textbf{0.8197} & \underline{0.5064} \\
Random initialization & \underline{0.2300} & \textbf{0.4436} & \underline{0.8296} & \underline{0.8938} & \underline{0.7787} & \underline{0.8115} & \textbf{0.5063} \\
\bottomrule
\end{tabular*}
\end{table*}

\section{Generalization and Further Analysis}
\label{sec:supp-analysis}

\begin{table*}[!tb]
\centering

\caption{Visual backbone generalization on THINGS-EEG2 (500\,ms). Results use three reader seeds and three generation seeds per participant. The three alternative backbones are compared with the CLIP RN50 reference in the main paper. Bold and underline denote the best and second-best values among the alternatives.}

\label{tab:supp-backbone}

\small

\setlength{\tabcolsep}{4pt}

\renewcommand{\arraystretch}{1.12}

\begin{tabular*}{\textwidth}{@{\extracolsep{\fill}}lrrrrrrr@{}}
\toprule
 & \multicolumn{2}{c}{Low-level} & \multicolumn{5}{c}{High-level} \\
\cmidrule(lr){2-3}\cmidrule(lr){4-8}
Backbone & PixCorr$\uparrow$ & SSIM$\uparrow$ & Alex(2)$\uparrow$ & Alex(5)$\uparrow$ & Inception$\uparrow$ & CLIP$\uparrow$ & SwAV$\downarrow$ \\
\midrule
RN34 & \underline{0.2291} & \textbf{0.4428} & \textbf{0.8402} & \textbf{0.9021} & \underline{0.7779} & \underline{0.8151} & \underline{0.5064} \\
CLIP RN101 & \textbf{0.2329} & \underline{0.4427} & 0.8378 & 0.8987 & 0.7778 & 0.8137 & 0.5085 \\
OpenCLIP ConvNeXt-Base & 0.2279 & 0.4411 & \underline{0.8394} & \underline{0.9002} & \textbf{0.7791} & \textbf{0.8156} & \textbf{0.5054} \\
\bottomrule
\end{tabular*}
\end{table*}

\begin{table}[!tb]
\centering

\caption{Parameter counts for retrieval and reconstruction. Frozen pretrained components are reported separately from trainable task modules (M: millions).}

\label{tab:supp-params}

\small

\setlength{\tabcolsep}{2pt}

\renewcommand{\arraystretch}{1.12}

\begin{tabular*}{\columnwidth}{@{\extracolsep{\fill}}lrr@{}}
\toprule
Parameter scope & Retrieval (M) & Reconstruction (M) \\
\midrule
Neural reader & 2.312 & 8.606 \\
\textbf{Trainable modules} & \textbf{10.446} & \textbf{13.071} \\
Frozen pretrained & 38.317 & 3901.680 \\
Full task pipeline & 48.763 & 3914.751 \\
Online query (cached gallery) & 6.510 & -- \\
\bottomrule
\end{tabular*}
\end{table}

\begin{table}[!tb]
\centering
\caption{Zero-shot 200-way image retrieval on Alljoined-1.6M (20 subjects; \%). Baseline values follow the original Alljoined study~\cite{alljoined2025}. Bold and underline denote the best and second-best reported results.}
\label{tab:supp-alljoined-retrieval}
\small
\setlength{\tabcolsep}{4pt}
\renewcommand{\arraystretch}{1.12}
\begin{tabular*}{\columnwidth}{@{\extracolsep{\fill}}lrr@{}}
\toprule
Method & Top-1$\uparrow$ & Top-5$\uparrow$ \\
\midrule
ATM-S~\cite{alljoined2025} & 0.50 & 2.00 \\
ENIGMA~\cite{alljoined2025} & \underline{6.00} & \underline{16.25} \\
\midrule
\textbf{Ours} & \textbf{23.43} & \textbf{48.88} \\
\bottomrule
\end{tabular*}
\end{table}

\subsection{Visual Backbone Generalization}

Table~\ref{tab:supp-backbone} evaluates ImageNet-pretrained RN34, CLIP RN101, and OpenCLIP ConvNeXt-Base on THINGS-EEG2 with 500\,ms inputs. Each backbone uses the same temporal reader design and reconstruction training protocol as CLIP RN50.

The three alternatives achieve comparable reconstruction performance, with PixCorr from 0.2279 to 0.2329, SSIM from 0.4411 to 0.4428, and CLIP identification from 0.8137 to 0.8156. The CLIP RN50 reference in the main experiments achieves 0.2350 PixCorr and 0.8197 CLIP identification under the matched setting with three reader seeds and three generation seeds per participant. These results show that the simple multi-stage readout transfers across different backbone architectures and pretraining strategies.

\subsection{Parameter Efficiency}

The framework uses lightweight task-specific neural and projection modules on top of externally pretrained frozen components. Table~\ref{tab:supp-params} distinguishes the trainable task parameters from the pretrained visual and generative components and reports the size of the cached-gallery retrieval query model.

Retrieval and reconstruction require 10.446M and 13.071M trainable task parameters, respectively. With gallery features precomputed, the online retrieval query model contains 6.510M parameters. The much larger frozen generative pipeline is counted separately and is not included in the 13.071M trainable reconstruction parameters.

\subsection{Temporal Sensitivity}

Figure~\ref{fig:supp-temporal} plots zero-shot EEG retrieval performance with cumulative observation windows of 100, 400, 500, 600, 800, and 1000\,ms using the main retrieval configuration. Top-1 accuracy rises from 25.72\% at 100\,ms to 87.42\% at 500\,ms, remaining above 86\% between 400 and 600\,ms. This trend supports the 500\,ms observation window used for the main EEG experiments.

Reconstruction exhibits a distinct temporal preference. On EEG Subject 08, the 500\,ms window yields 0.265 PixCorr, 0.449 SSIM, 0.824 Inception, and 0.843 CLIP identification. Extending the window to 700\,ms raises CLIP identification to 0.857 but reduces PixCorr to 0.251, indicating different temporal preferences for structural and semantic reconstruction.

\subsection{Evaluation on Alljoined-1.6M}

\label{sec:supp-alljoined}

To test the framework beyond research-grade recordings, we evaluate on Alljoined-1.6M~\cite{alljoined2025}, which includes 20 participants recorded with a 32-channel consumer-grade EEG device. We use the first 500\,ms ($32\times125$), 16,540 training images, and the same 200-way unseen-concept evaluation. We retain the four-stage visual representation foundation, lightweight temporal reader, and dual-branch reconstruction design, adapting only the reader input to 32 channels. Retrieval results average three training seeds per participant; reconstruction results average six reader seeds and three generation seeds per participant.

\textbf{Image retrieval.}

We evaluate 200-way zero-shot image retrieval on Alljoined-1.6M using the single symmetric contrastive objective in the main paper. Table~\ref{tab:supp-alljoined-retrieval} compares our results with ATM-S and ENIGMA as evaluated in the original Alljoined-1.6M study~\cite{alljoined2025}. Our method reaches 23.43\% Top-1 and 48.88\% Top-5 accuracy, compared with 6.00\% and 16.25\% for ENIGMA. These results demonstrate strong retrieval performance on consumer-grade EEG, extending our evaluation beyond THINGS-EEG2.

\textbf{Image reconstruction.}

We further apply the same semantic query bridge, linear spatial readout, and frozen generator to natural image reconstruction on Alljoined-1.6M. Table~\ref{tab:supp-alljoined-reconstruction} compares our results with ATM-S, ENIGMA, and Perceptogram using the seven metrics from the main paper. Baseline values are taken from the original Alljoined-1.6M study~\cite{alljoined2025}, and our results follow the reconstruction evaluation in Sec.~\ref{sec:supp-metrics}.

\onecolumn
\begin{minipage}{\textwidth}
\centering
\captionof{table}{Seven-metric image reconstruction on Alljoined-1.6M (20 subjects). Baseline values follow the original Alljoined study~\cite{alljoined2025}. Bold and underline denote the best and second-best reported results within each metric.}
\label{tab:supp-alljoined-reconstruction}
\small
\setlength{\tabcolsep}{4pt}
\renewcommand{\arraystretch}{1.12}
\begin{tabular*}{\textwidth}{@{\extracolsep{\fill}}lrrrrrrr@{}}
\toprule
 & \multicolumn{2}{c}{Low-level} & \multicolumn{5}{c}{High-level} \\
\cmidrule(lr){2-3}\cmidrule(lr){4-8}
Method & PixCorr$\uparrow$ & SSIM$\uparrow$ & Alex(2)$\uparrow$ & Alex(5)$\uparrow$ & Inception$\uparrow$ & CLIP$\uparrow$ & SwAV$\downarrow$ \\
\midrule
ATM-S~\cite{alljoined2025} & 0.0900 & 0.3740 & 0.5591 & 0.5825 & 0.5407 & 0.5625 & 0.6730 \\
ENIGMA~\cite{alljoined2025} & 0.0790 & \underline{0.4160} & 0.6362 & 0.6784 & \underline{0.5957} & \underline{0.6291} & \underline{0.6200} \\
Perceptogram~\cite{alljoined2025} & \underline{0.0940} & 0.4010 & \textbf{0.6736} & \textbf{0.6928} & 0.5818 & 0.5994 & 0.6370 \\
\midrule
\textbf{Ours} & \textbf{0.1205} & \textbf{0.4229} & \underline{0.6473} & \underline{0.6903} & \textbf{0.6044} & \textbf{0.6338} & \textbf{0.5972} \\
\bottomrule
\end{tabular*}
\end{minipage}
\par\vspace{8pt}
Our framework achieves the best reported values on five of seven metrics, including PixCorr (0.1205), SSIM (0.4229), Inception (0.6044), CLIP (0.6338), and SwAV (0.5972). Perceptogram leads on both AlexNet identification metrics, with our method ranking second. This result extends the strong structural and semantic reconstruction performance of the proposed dual-branch conditioning to consumer-grade EEG recordings.

\par\vspace{10pt}\noindent
\begin{minipage}{\textwidth}
\centering
\includegraphics[width=\textwidth]{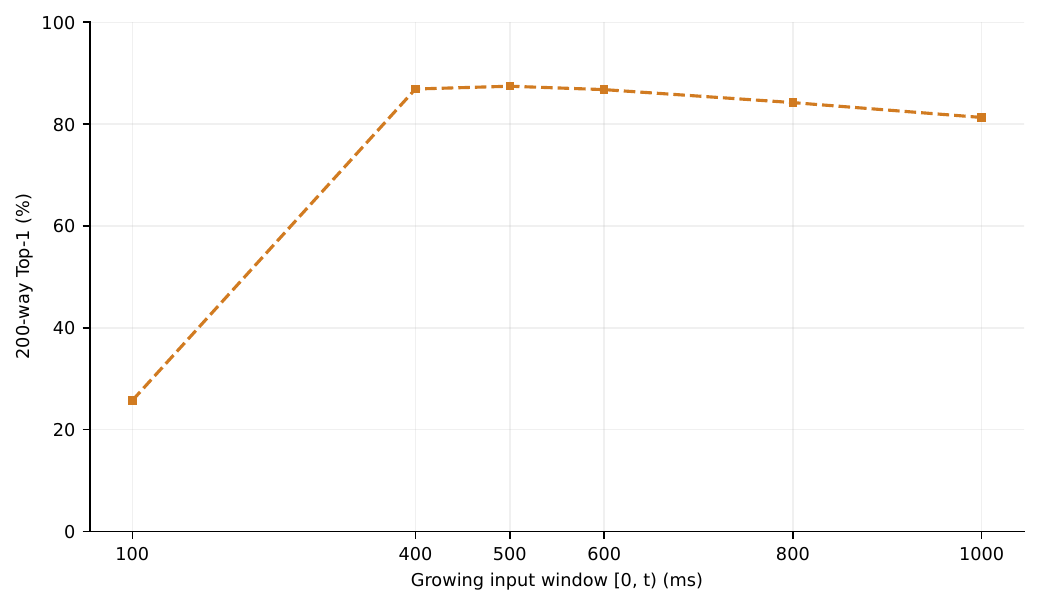}
\captionof{figure}{EEG observation-window sensitivity for 200-way zero-shot retrieval. Top-1 accuracy is averaged over three training seeds per participant and then over ten participants.}
\label{fig:supp-temporal}
\end{minipage}

\clearpage
\section{Qualitative Reconstruction Examples}
\label{sec:supp-qualitative}

Figure~\ref{fig:supp-reconstruction-examples} presents twelve
additional qualitative reconstruction examples on THINGS-EEG2
Subject 08, complementing the comparisons in
Fig.~\ref{fig:v5-3}. These examples provide a broader
visual comparison with ATM and BrainHiVE, supplementing
the quantitative results in Table~\ref{tab:supp-sub08}.

\par\addvspace{8pt}
\noindent\begin{minipage}{\textwidth}
\centering
\includegraphics[width=0.83\textwidth]{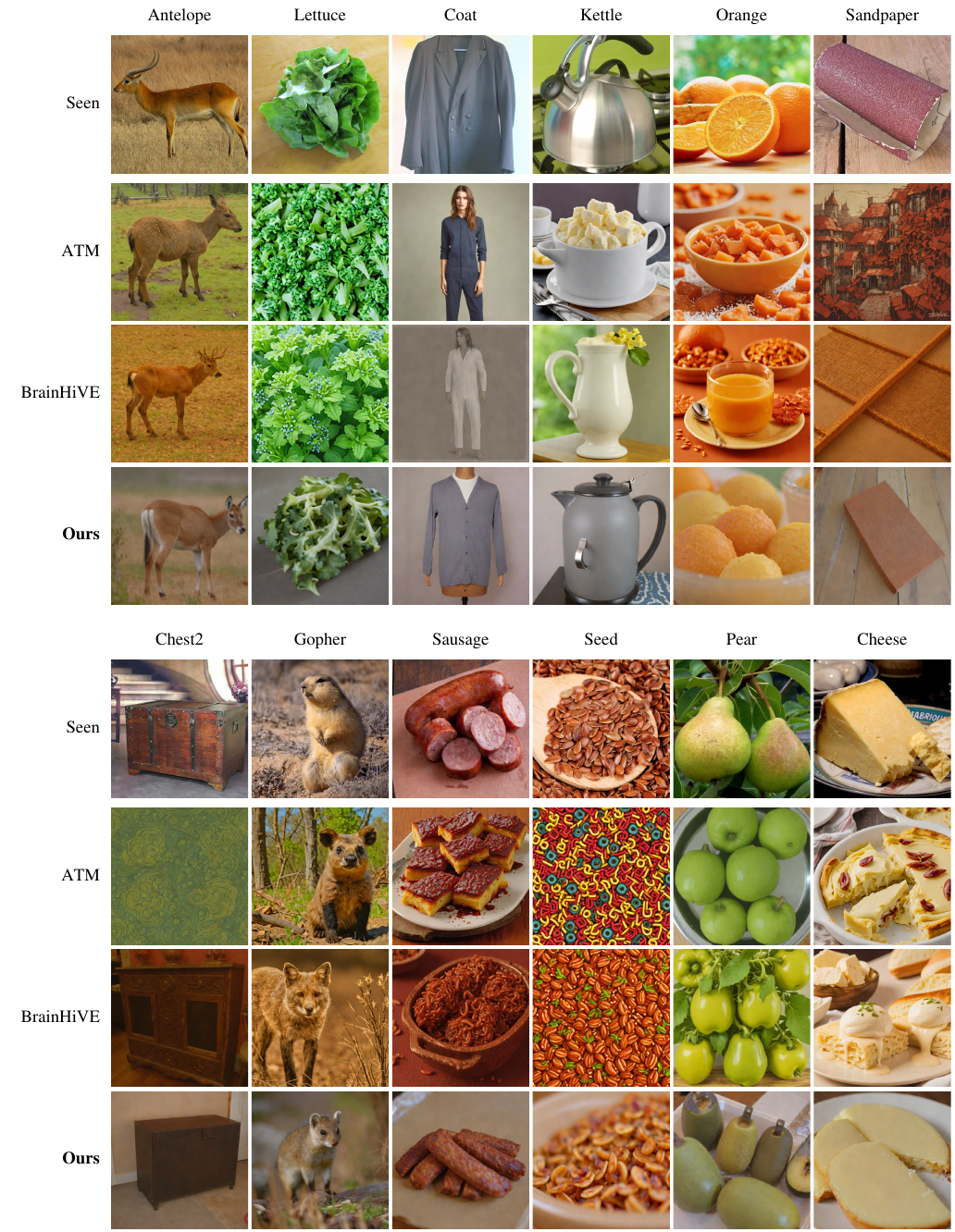}
\captionof{figure}{\textbf{Qualitative reconstruction on THINGS-EEG2 Subject 08.} Ground-truth images and reconstructions for twelve visual stimuli (500\,ms EEG input). ATM results are from the authors' release, while BrainHiVE is reproduced using its released implementation with a Subject-08-trained brain prior.}
\label{fig:supp-reconstruction-examples}
\end{minipage}
\end{document}